\documentclass[10pt,twocolumn,letterpaper]{article}

\newif\ifpreprintmode
\newif\ifshowpagenumbers
\preprintmodetrue
\showpagenumberstrue

\def\draftLabel{Anonymous Preprint Draft}

\usepackage[utf8]{inputenc}
\usepackage[T1]{fontenc}
\usepackage[
  letterpaper,
  textwidth=6.875in,
  textheight=8.875in,
  columnsep=0.3125in,
  top=0.875in,
  centering,
]{geometry}

\usepackage{amsmath,amssymb,amsfonts}
\IfFileExists{newtxtext.sty}{%
  \usepackage{newtxtext}%
  \IfFileExists{newtxmath.sty}{%
    
    \usepackage{newtxmath}%
    
  }{}%
}{%
  \usepackage{times}%
}

\usepackage{xspace}
\usepackage{etoolbox}
\usepackage[table]{xcolor}
\usepackage{fancyhdr}
\usepackage[font=footnotesize,labelfont=bf,skip=1.6pt]{caption}
\usepackage{graphicx}
\graphicspath{{./}{figures/}}
\usepackage{booktabs}
\usepackage{multirow}
\usepackage{tabularx}
\usepackage{array}
\usepackage{placeins}
\IfFileExists{microtype.sty}{\usepackage{microtype}}{}

\apptocmd{\normalsize}{%
  \setlength{\abovedisplayskip}{4.0pt plus 1.0pt minus 0.7pt}%
  \setlength{\belowdisplayskip}{4.0pt plus 1.0pt minus 0.7pt}%
  \setlength{\abovedisplayshortskip}{2.6pt plus 0.7pt minus 0.6pt}%
  \setlength{\belowdisplayshortskip}{2.6pt plus 0.7pt minus 0.6pt}%
}{}{}

\ifpreprintmode
  \ifshowpagenumbers
  \fi
\else
\fi
\fancypagestyle{plain}{%
  \fancyhf{}%
  \ifpreprintmode
    \ifshowpagenumbers
      \fancyfoot[C]{\thepage}%
    \fi
  \else
    \fancyhead[L]{\footnotesize\textsf{\draftLabel}}%
    \fancyfoot[C]{\thepage}%
  \fi
}

\ifpreprintmode
  \makeatletter
  \providecommand{\@LN}[2]{}%
  \providecommand{\@LN@col}[1]{}%
  \makeatother
\else
  \IfFileExists{lineno.sty}{%
    \usepackage[switch]{lineno}%
    \AtBeginDocument{\linenumbers}%
  }{}%
\fi

\makeatletter
\def\@maketitle{%
  \newpage
  \null
  \vskip .25em%
  \begin{center}%
    {\Large \bfseries \@title \par}%
    \vskip 1.15em%
    \ifpreprintmode
      {\large
        \lineskip .5em%
        \begin{tabular}[t]{c}%
          \@author
        \end{tabular}\par}%
    \else
      {\large \bfseries \draftLabel \par}%
    \fi
    \vskip 1.0em%
  \end{center}%
}
\renewcommand\section{\@startsection{section}{1}{\z@}%
   {-1.24ex \@plus -0.25ex \@minus -0.12ex}%
   {0.40ex \@plus 0.10ex}%
   {\large\bfseries}}
\renewcommand\subsection{\@startsection{subsection}{2}{\z@}%
   {-0.96ex \@plus -0.22ex \@minus -0.10ex}%
   {0.30ex \@plus 0.08ex}%
   {\normalsize\bfseries}}
\renewcommand\subsubsection{\@startsection{subsubsection}{3}{\z@}%
   {-0.84ex \@plus -0.18ex \@minus -0.08ex}%
   {0.26ex \@plus 0.06ex}%
   {\normalsize\bfseries}}
\renewcommand\paragraph{\@startsection{paragraph}{4}{\z@}%
   {0.36ex \@plus 0.10ex \@minus 0.05ex}%
   {-0.60em}%
   {\normalsize\bfseries}}
\DeclareRobustCommand\onedot{\futurelet\@let@token\@onedot}
\def\@onedot{\ifx\@let@token.\else.\null\fi\xspace}

 \def\vs{\emph{vs}\onedot}

\makeatother

\renewenvironment{abstract}{%
  \centerline{\large\bfseries Abstract}%
  \vspace{0.3em}%
  \small\noindent\ignorespaces
}{%
  \par\vspace{0.35em}%
}

\definecolor{oursrow}{HTML}{EFF6FF}
\definecolor{varrow}{HTML}{F0FDF4}
\definecolor{ceilrow}{HTML}{FEFCE8}
\definecolor{linkblue}{rgb}{0.21,0.49,0.74}
\definecolor{posgreen}{HTML}{047857}
\definecolor{negred}{HTML}{B91C1C}

\usepackage{xr}
\usepackage[pagebackref,breaklinks,colorlinks,allcolors=linkblue]{hyperref}
\usepackage[capitalize]{cleveref}
\crefname{section}{Sec.}{Secs.}
\Crefname{section}{Section}{Sections}
\Crefname{table}{Table}{Tables}
\crefname{table}{Tab.}{Tabs.}
\crefname{figure}{Fig.}{Figs.}
\Crefname{figure}{Figure}{Figures}
\crefname{equation}{Eq.}{Eqs.}

\newcommand{\method}{\textsc{VERA-3D}\xspace}
\newcommand{\dveg}{\textsc{ResidualDVEG}\xspace}
\newcommand{\best}[1]{\textbf{#1}}
\newcommand{\sbest}[1]{\underline{#1}}
\newcolumntype{Y}{>{\raggedright\arraybackslash}X}

\title{\texorpdfstring{\method: When Should an Agent Revise Its 3D Object Memory?}{VERA-3D: When Should an Agent Revise Its 3D Object Memory?}}

\hypersetup{pdftitle={VERA-3D: When Should an Agent Revise Its 3D Object Memory?},
 pdfauthor={Runxiang Wang, Jingwei Qi, Xiqing Guo}}
\author{
Runxiang Wang$^{1,2}$\qquad Jingwei Qi$^{1,2,3}$\qquad Xiqing Guo$^{1,2,*}$\\[0.3em]
{\small $^{1}$Aerospace Information Research Institute, Chinese Academy of Sciences, Beijing 100094, China}\\
{\small $^{2}$University of Chinese Academy of Sciences, Beijing 101408, China}\\
{\small $^{3}$School of Electronic, Electrical and Communication Engineering,}\\
{\small University of Chinese Academy of Sciences, Beijing 100049, China}\\[0.12em]
{\small $^{*}$Corresponding author: \texttt{guoxq100036@aircas.ac.cn}}}

\IfFileExists{supp.aux}{\externaldocument[peer:][nocite]{supp}}{}
\makeatletter
\newcommand{\peerlabel}[3]{%
  \@ifundefined{r@peer:#1}{\@namedef{r@peer:#1}{{#2}{}{}{}{}}}{}%
  \@ifundefined{r@peer:#1@cref}{\@namedef{r@peer:#1@cref}{{#3}{}{}{}{}}}{}}
\peerlabel{sec:supp_dev41}{A}{[section][1][]A}
\peerlabel{tab:supp_arkit_full}{S5}{[table][5][]S5}
\peerlabel{tab:supp_res_ablation}{S3}{[table][3][]S3}
\makeatother

\begin{document}
\makeatletter
\twocolumn[{%
  \begin{minipage}{\textwidth}
    \captionsetup{type=figure}
    \begin{center}%
      \vskip -0.25em%
      {\Large \bfseries \@title \par}%
      \vskip 0.30em%
      \ifpreprintmode
        {\large \lineskip .35em\begin{tabular}[t]{c}\@author\end{tabular}\par}%
      \else
        {\large \bfseries \draftLabel \par}%
      \fi
      \vskip 0.22em%
      \includegraphics[width=0.90\textwidth]{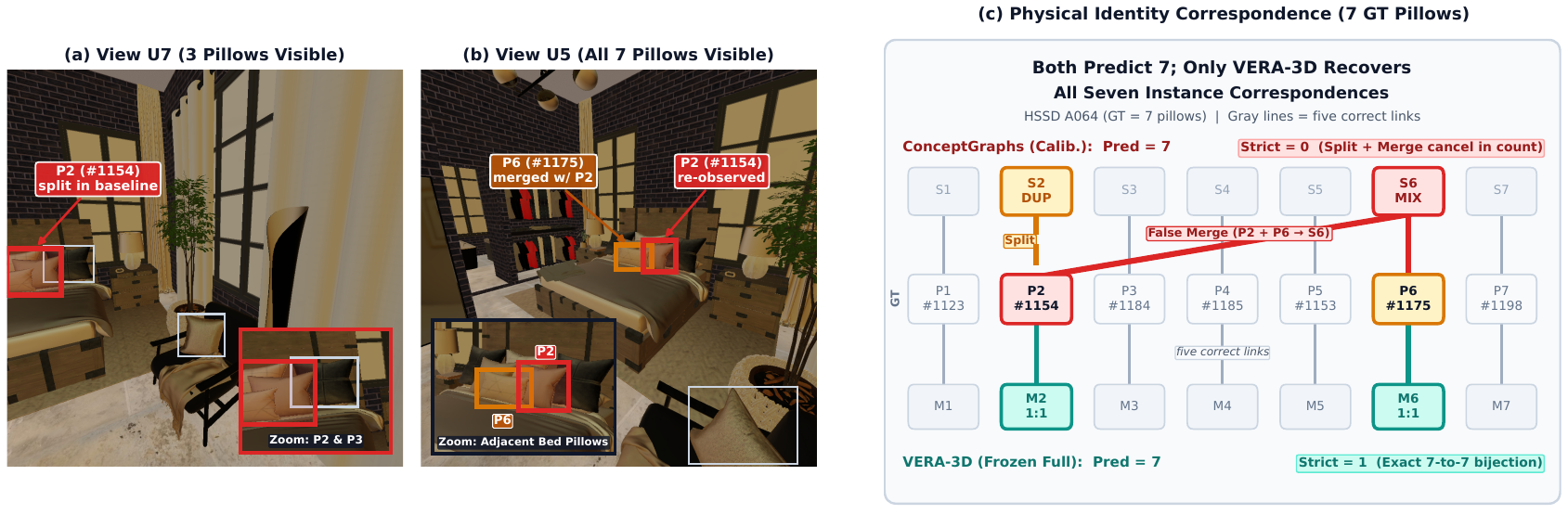}\par
    \end{center}%
    \vspace{-5pt}%
    \caption{\textbf{An exact count can hide identity errors.} Both methods count seven pillows on \textsc{HSSD} \texttt{A064}. A split cancels a merge in \textsc{ConceptGraphs}, while \method matches all seven instances.}%
    \label{fig:teaser}%
    \vspace{0.18em}%
  \end{minipage}%
}]
\thispagestyle{plain}
\makeatother

\begin{abstract}
When a detector misses an object on a return visit, should an agent remove it from its 3D memory? The same observation can arise when a real object is occluded, when the detector overlooks a visible object, or when the original detection was false. \method first determines whether the new view can inspect the previously observed surface. If it can, the method compares the projected surface with segmentation features and measures its depth relative to the surrounding scene. These cues determine how much the missed detection lowers the object's existence score. On 50 real \textsc{ARKitScenes} visits at 32 views, a rule calibrated on synthetic \textsc{HSSD} scenes reduces voxel-matched false positives from 2,930 to 1,463 relative to append-only memory, while misses increase from 426 to 429. In a post hoc analysis of 280 noisy simulated \textsc{HuScale} episodes that excludes previously inspected cases, the edge-sensitive variant corrects 16 decisions by a visibility-gated baseline without introducing a new error. Fifteen corrections come from retaining a real target that the baseline would have declined to select. In a separate dual-bottle task, guided verification and vision alone each complete 12 of 16 simulated deliveries. Across 96 decision episodes, they request an extra view in $36.5\%$ and $100\%$ of cases, respectively.
\end{abstract}

\section{Introduction}
\label{sec:intro}

Given a few views of a room with similar objects, \emph{when does a new view justify removing a stored object while preserving real objects seen only once?}
Spatial-memory benchmarks document both dropped facts and retained hallucinations (\emph{Theory of Space}~\cite{theoryofspace2026}, \emph{Lost in the Hallway}~\cite{lostinthehallway2026}, \textsc{OpenEQA}~\cite{majumdar2024openeqa}).
In Robot-Use Agents (\textsc{RUA})~\cite{roboharnessk1_2026,justrua2026}, corrupted records lead a robot to choose a look-alike or grasp an absent object.

Counting the right number of objects is insufficient to test a memory. In \cref{fig:teaser}, calibrated \textsc{ConceptGraphs}~\cite{gu2024conceptgraphs} reports seven pillows, the correct count, because splitting a pillow offsets merging two neighboring pillows. An existence update therefore requires two decisions: which physical object the record denotes, and what the new view reveals about that object. We test the first by removing either the target record or a similar distractor while holding the candidate count fixed (\cref{fig:exp2_matcher}).

\Cref{fig:arch} follows a cabinet (\texttt{A057}) with no matching detection on a revisit, although $42$ of its $48$ stored surface points remain visible.
\method (\emph{Verifiable Evidence-Regulated Association in 3D}) projects the stored surface into the new view and compares it with cached segmentation features from \textsc{SAM-L}~\cite{kirillov2023sam}. For the cabinet, the mask bounding box agrees with the projection (IoU $0.90$), and the surface protrudes $15.8\,\mathrm{cm}$ from the local background plane. The record survives the missed detection. In a contrasting example, a reflected lamp appears on a mirror but measures only $0.1\,\mathrm{cm}$ above its plane. The method removes that record.

These cases illustrate the limitation of using observation counts or visibility alone. A two-observation filter can discard a real object whose only other views are occluded~\cite{yang2025threedmem,tang2025onlineanyseg}. An append-only map can retain a spurious detection on a wall because the depth map contains no free space at the wall surface. Visibility-aware rules~\cite{wang2025ovoctreegraph,pbdag2026,correlatedmisses2026} avoid penalizing occluded objects, but a clear line of sight alone cannot distinguish the cabinet from the reflection.

We make three contributions:
\begin{itemize}
  \setlength{\itemsep}{0.1pt}\setlength{\parskip}{0pt}\setlength{\topsep}{0.8pt}
  \item We introduce a revision rule for objects detected in only one view. It combines mask agreement and local depth relief on an inspectable surface and discounts repeated misses with a logarithmic update (\S\ref{sec:method}).
  \item We measure false-record removal separately from the deletion of real objects. With parameters fixed on \textsc{HSSD}, the four-view calibration roughly halves voxel-matched false positives on \textsc{ARKitScenes}~\cite{baruch2021arkitscenes} at 32 views relative to append-only memory, at the cost of three additional misses. Tests on \textsc{Replica}~\cite{straub2019replica} distinguish the contribution of verification from that of visibility alone (\S\ref{sec:exp_real}).
  \item We test when this distinction matters for an agent. Matched record deletions reveal identity errors even when counts agree. In simulated target selection and delivery, we measure wrong selections, unnecessary deferrals, additional observations, and completed deliveries separately (\S\ref{sec:exp_active}, \S\ref{sec:exp_huscale}).
\end{itemize}

\section{Related Work}
\label{sec:related}

\paragraph{Open-Vocabulary 3D Mapping \& Silent-View Evidence.}
Mapping update rules diverge when a stored location is visible yet unmatched by the detector.
We compare the published update rules under shared object proposals. \textsc{ConceptGraphs}~\cite{gu2024conceptgraphs} merges records using spatial and \textsc{CLIP} similarity. With a minimum of two observations, our implementations of \textsc{3D-Mem}~\cite{yang2025threedmem}, \textsc{OnlineAnySeg}~\cite{tang2025onlineanyseg}, and \textsc{OVI-MAP}~\cite{ovimap2026} discard once-seen objects.
\textsc{ReView}~\cite{review2026} votes over projected candidate masks, and \textsc{OmniSLAM}~\cite{omnislam2026} checks leave-one-view-out detection consistency.
Closest to our eligibility check, \textsc{OV-Octree-Graph}~\cite{wang2025ovoctreegraph} compares detections with visible regions, while \textsc{LTC-Mapping}~\cite{ltcmapping2022} and \textsc{PBD-AG}~\cite{pbdag2026} discount occluded or off-frustum misses~\cite{correlatedmisses2026}. On eligible silent views, \method goes beyond detector absence by inspecting cached \textsc{SAM-L} embeddings and local depth relief.

\paragraph{Change Detection \vs Static Phantoms.}
Multi-scan change detectors (\textsc{SceneDiff}~\cite{scenediff2026}, \textsc{STILL}~\cite{still2026}) target scene additions, removals, and moves.
We study static scenes where spurious initial detections sit flush on surfaces ($dz{\approx}0$), leaving minimal free-space ray evidence.

\paragraph{Identity Persistence \& \textsc{RUA}.}
Prior work evaluates identity drift~\cite{onescenebench2026,cia2026}, egocentric or dynamic object memory~\cite{repin2026,dejavenu2026}, and occlusion swaps~\cite{crossvisgap2026}; we instead contrast target \vs matched-bystander removal at fixed count ($|M|{-}1$).
Building on pre-action grounding~\cite{roboharnessk1_2026,justrua2026,spark2026} and active verification~\cite{beyondsce2026,selectivecommitment2026,affordharness2026}, we test select/re-observe/defer decisions on static scans and in \textsc{HuScale}~\cite{cai2026huscale} humanoid scenes, alongside \textsc{MuJoCo}~\cite{todorov2012mujoco}/\textsc{SONIC}~\cite{luo2026sonic} closed-loop execution trials.

\section{Method}
\label{sec:method}

\begin{figure*}[t]
  \centering
  \includegraphics[width=\textwidth]{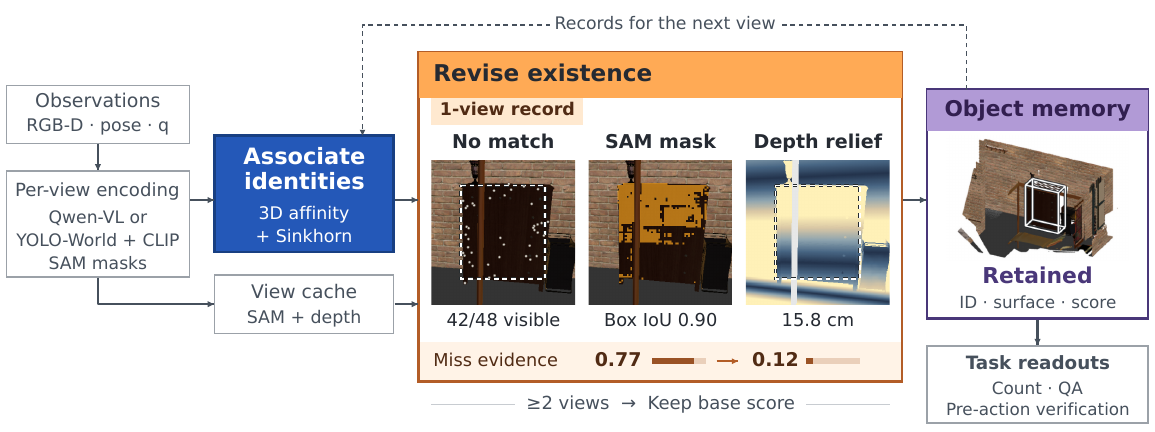}
  \vspace{-3pt}
  \caption{\textbf{\method architecture.} On a revisit with no matching detection, the SAM mask and depth relief support the \textsc{HSSD} \texttt{A057} cabinet, reducing miss evidence from $0.77$ to $0.12$. The record is retained.}
  \label{fig:arch}
  \vspace{-2pt}
\end{figure*}

At time $t$, the agent has acquired $\mathcal{O}_{1:t}{=}\{(I_\tau,D_\tau,T_\tau)\}_{\tau=1}^t$: color, depth, and camera pose for each view. For video without camera poses, we estimate metric depth~\cite{yang2024depthanythingv2} and use visual odometry. The query $q$ determines which objects to propose and select. New detections are first associated with stored records. For a record supported by only one detection, the method identifies other views that could observe its surface and uses evidence in those views to revise its existence score (\cref{fig:arch}).
Each slot $m_j{=}(\mathbf{X}_j,\mathbf{n}_j,\mathbf{f}_j,\mathcal{V}(m_j),\ell_j)\in\mathcal{M}_t$ holds 48 world-frame surface points, PCA unit normal $\mathbf{n}_j{\in}\mathbb{S}^2$, visual tokens $\mathbf{f}_j$, supporting views $\mathcal{V}(m_j)$ ($n_{\text{conf}}{=}|\mathcal{V}|$), and existence logit $\ell_j{\in}\mathbb{R}$.

\subsection{Lifting Detections and Associating Objects}
\label{sec:method_sinkhorn}

Both front ends consume full uncropped frames resized to the native encoder resolution: \textbf{Track~A} pairs single-frame VLM boxes (\textsc{Qwen3-VL-4B-Instruct}~\cite{bai2025qwen3vl}; cached \textsc{ActiveBench-3D} pools also include \textsc{Qwen2.5-VL-7B}~\cite{bai2025qwen25vl}) with \textsc{SAM-L}~\cite{kirillov2023sam} masks; \textbf{Track~B} (\textbf{Zero-VLM}) uses \textsc{YOLOv8x-World}~\cite{cheng2024yoloworld}, \textsc{SAM-L}, and \textsc{CLIP-ViT-B/32}~\cite{radford2021clip}.
Each frame's \textsc{SAM-L} embedding $\mathbf{E}_t{\in}\mathbb{R}^{256\times 64\times 64}$ is cached for re-verification.
For transfer from \textsc{HSSD}~\cite{khanna2024hssd} to real scans (\textsc{HM3D}~\cite{ramakrishnan2021hm3d}, \textsc{Replica}~\cite{straub2019replica}, \textsc{ARKitScenes}~\cite{baruch2021arkitscenes}), unary features drop global $(X_{\text{world}},Z_{\text{world}})$ and dataset IDs, keeping local range, elevation, extent, interiority, and $\tilde{\nu}_i{=}\log(1{+}\text{void}_i/\tau_0)$.

Between $M$ active records and $N_t$ detections in frame $t$, cross-view relational attention and a symmetric MLP predict affinity logits $S_{i,j}$ from 3D Chamfer distance, box overlap, ray compatibility $\mathbf{r}_{i\leftrightarrow j}$, and $4{\times}4$ part-aligned appearance similarity.
A visibility-conditioned \textbf{dustbin head} outputs $d_i^{\text{mem}}{=}h_\psi(\mathbf{h}_i^{\text{mem}},\mathbf{r}_{i\to t})$ and $d_j^{\text{new}}{=}h_\psi(\mathbf{h}_j^{\text{new}},\mathbf{r}_{j\to 1:t-1})$ to form the $(M{+}1){\times}(N_t{+}1)$ log-affinity matrix $\bar{\mathbf{S}}$~\cite{cuturi2013sinkhorn,sarlin2020superglue}.
After $L{=}6$ log-Sinkhorn iterations with slack marginals $(\mu_{M+1}{=}N_t,\nu_{N_t+1}{=}M)$ yielding $\mathbf{P}$, we column-normalize $\tilde{P}_{i,j}{=}P_{i,j}/\sum_{k=1}^{M+1}P_{k,j}$ ($1{\le}i{\le}M{+}1$):
\begin{equation}
  \begin{aligned}
    \tilde{P}_{\text{novel}}(a_j) &= \tilde{P}_{M+1,j}, \\
    m_{\text{unm}}(a_j) &= \tilde{P}_{\text{novel}}(a_j) - \max_{1\le i\le M}\tilde{P}_{i,j},
  \end{aligned}
  \label{eq:sinkhorn}
\end{equation}
where $m_{\text{unm}}(a_j){>}0$ marks \texttt{NEW} as top assignment in counterfactual diagnostics (\S\ref{sec:exp_active}).
Online rollout uses descending greedy 1-to-1 matching accepting $0.60\,P_{i,j}{+}0.40\,\sigma(S_{i,j})\ge\tau_{\text{sink}}$ within a $1.5\,\text{m}$ centroid guard (plus disjoint-view fragment consolidation); records with $n_{\text{conf}}{\ge}2$ are confirmed, and unmatched detections start provisional records ($n_{\text{conf}}{=}1$).

\subsection{Visibility and the Cost of Repeated Misses}
\label{sec:method_dveg}

Confirmed records ($n_{\text{conf}}{\ge}2$) are exempt from existence penalties.
For each single-view record $m$ (initialized in $v_0$) and every other acquired view $v{\neq}v_0$ ($v{>}v_0$ and $v{<}v_0$), projecting $\mathbf{X}_m$ via $T_v^{-1}$ yields frustum fraction $f_{\text{in}}$, occlusion $f_{\text{occ}}$, depth void $f_{\text{void}}$, front-facing cosine $\kappa_{\text{norm}}{=}\max(0,\cos(\mathbf{n}_m,\mathbf{v}_{m\to v}))$, and empty-surface agreement $r_{\text{empty}}$.
Only in-frame, front-facing, unobstructed views with valid depth enter $\mathcal{V}_{\text{ok}}(m)$ with weight $w_{\text{ext}}(m,v){>}0$. All other views contribute zero to $E_{\text{vis}}(m)$. We recompute the score from the initial logit at each evaluation so that an observation is counted only once:
\begin{equation}
\begin{aligned}
  \hat{\ell}_m &= \ell_{\text{base}}(m) - \mathbf{1}[n_{\text{conf}}(m){=}1]\Big[
    \lambda\log\!\big(1 + E_{\text{vis}}(m)\big) \\
  &\qquad\qquad + \mathbf{1}[\text{void}_m{>}0.015]\,\psi_\theta(\boldsymbol{\xi}_m)\Big], \\
  E_{\text{vis}}(m) &= \sum_{v\in\mathcal{V}_{\text{ok}}(m)} w_{\text{ext}}(m,v)\,\big(1 - s_{\text{vis}}(m,v)\big),
\end{aligned}
\label{eq:rdveg}
\end{equation}
with scale $\lambda{>}0$, physical support $s_{\text{vis}}(m,v){\in}[0,0.92]$ (\S\ref{sec:method_samrel}; capped so strong support only attenuates eligible misses), and a \emph{separate} source-geometry penalty $\psi_\theta(\boldsymbol{\xi}_m){\ge}0$ active only when $\text{void}_m{>}0.015$ (ablated in \texttt{NO-VOID}; retain if $\hat{\ell}_m{\ge}\tau_{\text{keep}}$).

\paragraph{Properties of the update.}
\emph{Preservation.} The update is exactly zero when $n_{\text{conf}}{\ge}2$, or when $\mathcal{V}_{\text{ok}}{=}\emptyset$ and $\text{void}_m{\le}0.015$. Of 279 records, 190 satisfied these conditions. Their largest absolute numerical deviation was $2.95{\times}10^{-7}$.

\emph{Repeated misses.} The derivative of $\log(1+E)$ is $1/(1+E)$. Each additional unit of evidence has less influence than the preceding one, although the accumulated penalty remains unbounded. With eight views of armchair \texttt{A049}, for example, continuous \textsc{PBD-AG} reduces its score to $-1.65$. Both calibrations of \method retain it ($+0.57$ and $+1.58$). For video with estimated pose uncertainty $\hat{\sigma}_{\text{pose}}$, we increase the spatial tolerance to $r_{\text{soft}}{=}r_0{+}\kappa_r\hat{\sigma}_{\text{pose}}$ and multiply $w_{\text{ext}}$ by $\overline{\text{conf}}_v/(1{+}\hat{\sigma}_{\text{pose}}/\sigma_0)$.

\subsection{Segmentation Agreement and Local Depth Relief}
\label{sec:method_samrel}

Prior visibility gates set $s_{\text{vis}}{\equiv}0$~\cite{wang2025ovoctreegraph,pbdag2026} or rely on unmatched boxes $s_{\text{soft,3D}}$ within $0.48\,\text{m}$.
For each $v{\in}\mathcal{V}_{\text{ok}}(m)$, we project visible points $\mathbf{X}_m$ into view $v$ (with offset $+y_{\text{floor}}$ in multi-level scenes), form pixel box $B_{\text{proj}}$, and extract two cues without re-running the image encoder or cropping:
\begin{itemize}
  \setlength{\itemsep}{0.1pt}\setlength{\parskip}{0pt}\setlength{\topsep}{0.8pt}
  \item \emph{Feature cosine ($f_{\text{cos}}$):} Bilinearly sample cached $\mathbf{E}_{v_0}$ and $\mathbf{E}_v$ at corresponding projections, average pairwise cosines into $\bar{c}_{\text{pt}}$, and set $f_{\text{cos}}{=}\operatorname{clip}((\bar{c}_{\text{pt}}{-}0.25)/0.55,0,1)$.
  \item \emph{Mask-box coherence ($f_{\text{iou}}$):} On static scans, prompt \textsc{SAM-L}'s native \texttt{FP16} decoder with up to four projected foreground points (\textsc{HuScale} also supplies $B_{\text{proj}}$) and take max \emph{bounding-box} IoU across its three $256^2$ mask hypotheses $\{M_k\}$:
  \begin{equation}
    f_{\text{iou}}(m,v) = \max_{k\in\{1,2,3\}} \operatorname{IoU}\!\big(\operatorname{bbox}(M_k),\, B_{\text{proj}}^{(256)}\big).
    \label{eq:samiou}
  \end{equation}
\end{itemize}
With frame embeddings already computed, the median mask-decoder time on an RTX~5090 Laptop GPU is $5.549\,\mathrm{ms}$ for a single half-precision query and $6.581\,\mathrm{ms}$ for a batch of eight ($0.823\,\mathrm{ms}$ per query). We measured 100 calls after 10 warm-up calls. These timings exclude frame encoding.

\paragraph{Local Depth Relief ($f_{\text{rel}}$).}
We lift valid depth in a $1.85\times$ background ring around $B_{\text{proj}}$ ($|d{-}z_{\text{site}}|{\le}0.85\,\text{m}$), fit plane $(\mathbf{c}_{\text{ring}},\mathbf{n}_{\text{plane}})$ via SVD on centered 3D ring points ($\ge 14$ points; ${\sim}0.10\,\text{ms/query}$ CPU), and take unsigned median absolute foreground distance:
\begin{equation}
  \begin{aligned}
    r &= \operatorname{median}_i \big|(\mathbf{p}_i - \mathbf{c}_{\text{ring}})^\top \mathbf{n}_{\text{plane}}\big|, \\
    f_{\text{rel}} &= \operatorname{clip}\!\big(r / 0.25\,\text{m},\, 0,\, 1\big).
  \end{aligned}
  \label{eq:relief}
\end{equation}

\paragraph{Analytical Support Score.}
Our primary rule (\textbf{\method \textsc{SAM+Rel}}) combines $s_{\text{soft,3D}}$ with four fixed, unfitted weights:
\begin{equation}
\begin{aligned}
  g_{\text{anal}}(m,v) &= 0.35 f_{\text{iou}} + 0.35 f_{\text{cos}} + 0.15 f_{\text{rel}}^{\text{src}} + 0.15 f_{\text{rel}}^{\text{tgt}}, \\
  s_{\text{vis}}(m,v) &= \operatorname{clip}\!\big(\max(s_{\text{soft,3D}},\, g_{\text{anal}}),\, 0,\, 0.92\big).
\end{aligned}
\label{eq:svis}
\end{equation}
We hold the feature weights, association model, and source-geometry penalty fixed and calibrate $\lambda$ on ten synthetic \textsc{HSSD} development scenes. Calibration at four views gives $\lambda_{K4}{=}9.44$. Calibration across four, six, and eight views gives $\lambda_{\text{MH}}{=}4.55$, which penalizes missed detections less strongly.
As a learned ablation, a nonnegative ($w{\ge}0$) $L_2$-logistic head $g_{\text{mono}}{=}\sigma(\mathbf{w}^\top\mathbf{f}_9{+}b)$ is fit on $307$ pairs from $37$ active scenes of $41$ disjoint \textsc{HSSD} buildings (\texttt{DEV-41}; Supp.~\S\ref*{peer:sec:supp_dev41}).
For slender simulated bottles (\S\ref{sec:exp_huscale}), we also test $g_{\text{edge}}{=}0.25 f_{\text{iou}}{+}0.20 f_{\text{cos}}{+}0.10\bar{f}_{\text{rel}}{+}0.45\bar{f}_{\text{edge}}$ (reusing 75th-percentile perimeter depth jump $f_{\text{edge}}$ from $\mathbf{f}_9$, scalar $\lambda$ calibrated on \texttt{DEV-20}), scaled by $0.15\times$ when $f_{\text{pass}}{\ge}0.60$ and $f_{\text{surf}}{<}0.20$.

\section{Experiments}
\label{sec:experiments}

\subsection{Datasets, Calibration, and Evaluation}
\label{sec:exp_setup}

We evaluate object memory at three levels: individual records in indoor scans, instance identity and answers across views, and target selection before action. The indoor datasets are \textsc{ARKitScenes}~\cite{baruch2021arkitscenes}, \textsc{Replica}~\cite{straub2019replica}, \textsc{ScanNet}~\cite{dai2017scannet}, \textsc{ScanNet++}~\cite{yeshwanth2023scannetpp}, \textsc{Matterport3D}, \textsc{HM3D}~\cite{ramakrishnan2021hm3d}, and \textsc{HSSD}~\cite{khanna2024hssd}. For transfer to real scans, the memory parameters are set on synthetic \textsc{HSSD} development data. Two experiments use different calibration protocols: five-fold answer fusion on \textsc{VSI-Bench}, and a scalar threshold per rule and sensing condition on 20 separate \textsc{HuScale} development episodes.
\begin{enumerate}
  \setlength{\itemsep}{0.05pt}\setlength{\parskip}{0pt}\setlength{\topsep}{0.6pt}
  \item \textbf{\textsc{ARKitScenes 3DOD Val-50}~\cite{baruch2021arkitscenes}:} $50$ uniformly sampled real iPad LiDAR validation visits ($536$ 17-class OBBs; $2.82\,\text{cm}$ median residual; $4{,}320$ cached queries) at $K{\in}\{8,16,32\}$.
  \item \textbf{\textsc{Replica v1.0}~\cite{straub2019replica}:} $285$ mesh instances, $8$ rooms, $K{\in}\{4,8,16,32\}$.
  \item \textbf{\textsc{VSI-Bench}~\cite{yang2025vsibench}:} $251$ debiased / $565$ full counting questions ($202$ rooms, pose-free video).
  \item \textbf{\textsc{OST-Bench}~\cite{lin2025ostbench} (NeurIPS'25):} $315$ \texttt{Counting} + $97$ \texttt{Existence} turns ($286$ real scans).
\item \textbf{Multi-view identity.} \textsc{ActiveBench-3D} contains 85 tasks at four, six, and eight views. Regime~A contains 47 three-view tasks. Both use \textsc{Explore-EQA}~\cite{ren2024exploreeqa} trajectories. Together they cover 37 evaluation buildings.
\item \textbf{\textsc{HuScale}~\cite{cai2026huscale}.} The pre-action task comprises 300 procedural \textsc{MuJoCo}~\cite{todorov2012mujoco} episodes, with 75 in each of four conditions: similar bottles, occlusion with blur, a planar decoy versus a bottle, and occlusion followed by removal. All policies receive the same initial target location assisted by ground-truth projection. A separate two-bottle task removes this assistance and uses the same calibrated thresholds. We evaluate physical execution with the simulated Unitree~G1 and \textsc{SONIC} controller~\cite{luo2026sonic}.
\end{enumerate}

\begin{figure*}[t]
  \centering
  \includegraphics[width=0.94\textwidth]{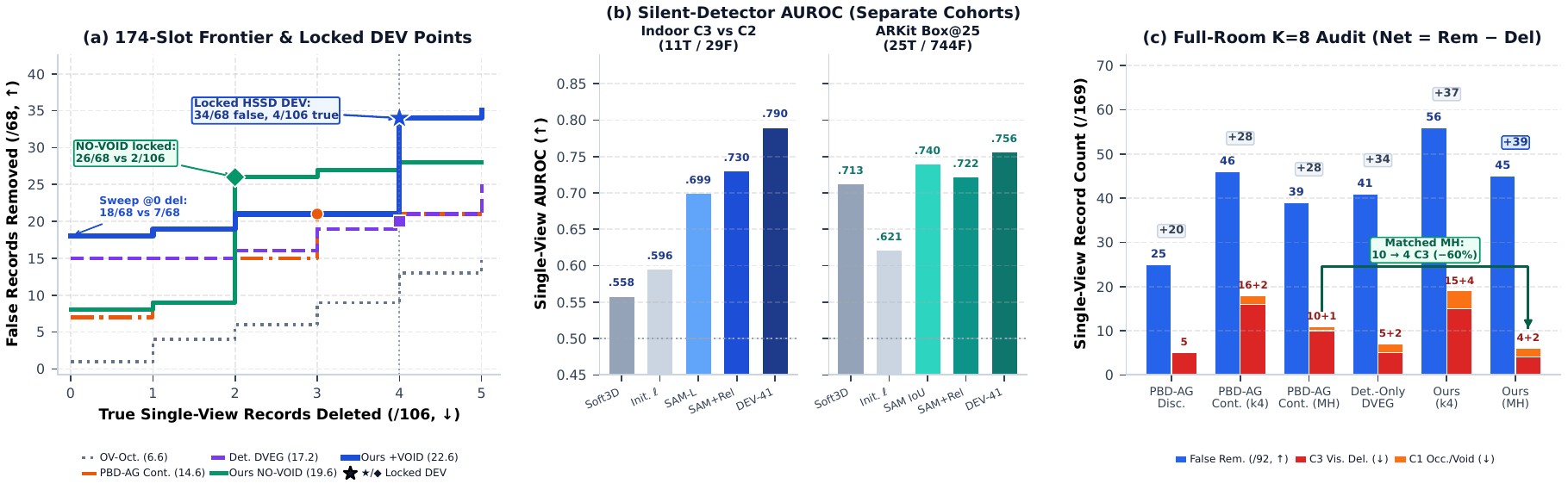}
  \vspace{-3pt}
  \caption{\textbf{Revising single-detection records.} (a) False removals versus true deletions at four views. (b) AUROC for distinguishing real from spurious records on visible misses. (c) True deletions and false removals at eight views.}
  \label{fig:exp1_4cell}
  \vspace{-2pt}
\end{figure*}

We compare nine implementations on identical proposals within each evaluation: \textsc{ConceptGraphs}~\cite{gu2024conceptgraphs}, \textsc{3D-Mem}~\cite{yang2025threedmem}, \textsc{OnlineAnySeg}~\cite{tang2025onlineanyseg}, \textsc{OV-Octree-Graph}~\cite{wang2025ovoctreegraph}, \textsc{OVI-MAP}~\cite{ovimap2026}, \textsc{PBD-AG}~\cite{pbdag2026}, \textsc{CIA}~\cite{cia2026} (RGB-only), \textsc{ReView}~\cite{review2026}, and \textsc{OmniSLAM}~\cite{omnislam2026}. We compare both standalone mapping rules and revision rules applied to the same frozen associations, isolating the effect of revision in the latter comparison. Static scans use the $256^2$ half-precision \textsc{SAM-L} mask decoder. The simulation uses \textsc{SAM-B}.

\subsection{Distinguishing Overlooked Objects from False Records}
\label{sec:exp_revision}

\begin{table}[t]
  \centering
\caption{\textbf{Four-view revision of 174 single-detection records.} Of 106 real records, 95 were occluded (C1) and 11 visible (C3). Of 68 false records, 29 were visible (C2) and 39 occluded (C4). The threshold sweep permits at most $k$ deletions of real records. $\mathrm{M}_{0..4}$ averages the five operating points. DEV uses the threshold selected on \textsc{HSSD}.}
  \label{tab:exp1_4cell}
  \footnotesize
  \setlength{\tabcolsep}{2.1pt}
  \renewcommand{\arraystretch}{0.92}
  \resizebox{\columnwidth}{!}{%
  \begin{tabular}{lccccccc}
    \toprule
    \textbf{Revision Policy (Same 174 Slots)} & \textbf{@0}$\uparrow$ & \textbf{M$_{0..4}$}$\uparrow$ & \textbf{C1}$\downarrow$ & \textbf{C3}$\downarrow$ & \textbf{C2}$\uparrow$ & \textbf{C4}$\uparrow$ & \textbf{DEV (Net)}$\uparrow$ \\
    \midrule
    \multicolumn{8}{l}{\emph{I. External Visibility-Blind \& Visibility-Gated Rules:}} \\
    \textsc{3D-Mem}(2) / \textsc{OAS}(2) (Off.)$^\ddagger$ & --- & --- & $95$ & $11$ & $29$ & $39$ & $68/106$ ($-38^*$) \\
    \textsc{Correlated-Miss}~\cite{correlatedmisses2026} & $3$ & $6.6$ & $4$ & $\best{0}$ & $6$ & $4$ & $27/30$ ($-3$) \\
    \textsc{OV-Octree-Graph} (ICCV'25)~\cite{wang2025ovoctreegraph} & $1$ & $6.6$ & $2$ & $2$ & $11$ & $2$ & $18/7$ ($+11$) \\
    \textsc{PBD-AG} (\S 3.3 Disc.)~\cite{pbdag2026} & $7$ & $12.6$ & $\best{0}$ & $3$ & $14$ & $2$ & $9/1$ ($+8$) \\
    \textsc{PBD-AG} (Cont.\ $\sum w_{\text{ext}}$) & $7$ & $14.6$ & $\best{0}$ & $3$ & $19$ & $2$ & $21/3$ ($+18$) \\
    \midrule
    \multicolumn{8}{l}{\emph{II. Detector-Only Ablation Ladder (Same Visibility Gate):}} \\
    Ray Pass-Through Only ($dz$ Carving) & $0$ & $0.0$ & $\best{0}$ & $\best{0}$ & $0$ & $0$ & $0/0$ ($0$) \\
    Vis.\ Only / $e_{\text{phys}}\!\cdot\!w_{\text{div}}$$^\ddagger$ & $2/5$ & $8.6/13.4$ & $\best{0}$ & $3$ & $17$ & $2$ & $12/2$ ($+10$) \\
    $+$ Local \textsc{Soft3D} (No \textsc{SAM}/Relief) & $5$ & $13.4$ & $\best{0}$ & $4$ & $18$ & $2$ & $17/3$ ($+14$) \\
    Det.-Only \dveg (\texttt{NoScan} / \texttt{Full})$^\ddagger$ & $4/15$ & $11.8/17.2$ & $2$ & $2$ & $13$ & $8$ & $20/4$ ($+16$) \\
    \midrule
    \multicolumn{8}{l}{\emph{III. \textbf{Ours: Cached \textsc{SAM-L} + SVD 3D Relief ($256^2$ FP16)}:}} \\
    \texttt{NO-VOID} Anal.\ \textsc{SAM} IoU & $9$ & $17.2$ & $\best{0}$ & $4$ & $25$ & $2$ & $16/2$ ($+14$) \\
    \texttt{NO-VOID} Anal.\ \textsc{SAM} Log & $8$ & $18.2$ & $\best{0}$ & $3$ & $25$ & $2$ & $16/2$ ($+14$) \\
    \rowcolor{varrow}
    \texttt{NO-VOID} \textbf{Anal.\ \textsc{SAM+Rel}} & $8$ & $19.6$ & $\best{0}$ & $4$ & $\best{26}$ & $2$ & $26/2$ ($\sbest{+24}$) \\
    \texttt{+VOID} Anal.\ \textsc{SAM} Log & $18$ & $20.4$ & $2$ & $2$ & $19$ & $\best{10}$ & $26/4$ ($+22$) \\
    \texttt{+VOID} \texttt{DEV-41} Full-Mono & $\best{19}$ & $\sbest{21.4}$ & $2$ & $2$ & $18$ & $\best{10}$ & $28/5$ ($+23^\dagger$) \\
    \rowcolor{oursrow}
    \textbf{\texttt{+VOID} \method (\textsc{SAM+Rel})} & $\sbest{18}$ & $\best{22.6}$ & $2$ & $2$ & $24$ & $\best{10}$ & $\best{34/4}$ ($\best{+30}$) \\
    \bottomrule
  \end{tabular}%
  }
  \par\vspace{1pt}
  {\scriptsize $^*$A two-detection minimum removes all $106$ single-detection true records. $^\dagger$Linear variant of \texttt{DEV-41} Full-Mono: $\text{M}_{0..4}{=}22.0$, DEV $28/4$ ($+24$). $^\ddagger$Paired rows report the second variant in C1--C4 and DEV.\par}
  \vspace{-2pt}
\end{table}

At four views, \method removes 34 of 68 false records and 4 of 106 real records. With the same associations and four-view calibration, continuous \textsc{PBD-AG} removes 21 false and 3 real records, and the detector-only update removes 20 false and 4 real records (\cref{tab:exp1_4cell,fig:exp1_4cell}). Omitting the source-geometry term reduces removals to 26 false and 2 real records. Thus part of the gain in false-record removal comes at a cost to real objects.

We next consider locations that were visible but had no new detection: 11 overlooked real objects and 29 false records. The area under the receiver operating characteristic curve (AUROC) is 0.558 for detector-based \textsc{Soft3D}, 0.699 for segmentation alone, and 0.730 after adding depth relief. A monotone score fitted on separate \textsc{HSSD} buildings reaches 0.790. At eight views, under matched multi-horizon calibration, continuous \textsc{PBD-AG} deletes ten visible real records and \method deletes four.

\subsection{Transfer to Real Indoor Scans}
\label{sec:exp_real}

\begin{figure*}[t]
  \centering
  \includegraphics[width=0.93\textwidth]{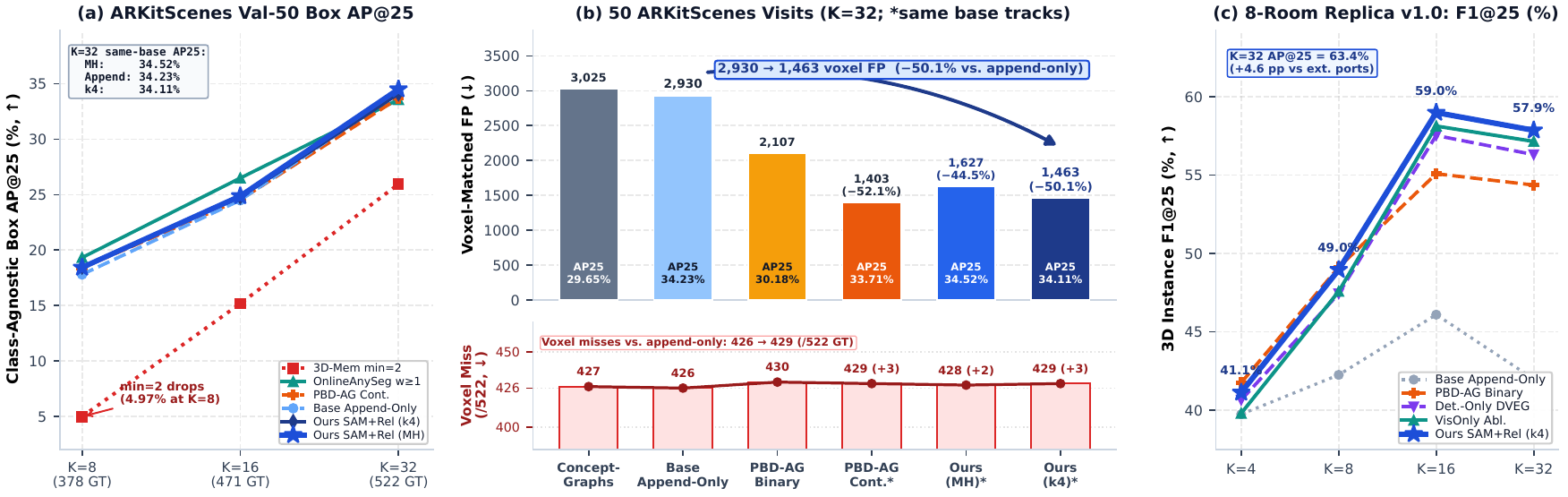}
  \vspace{-3pt}
  \caption{\textbf{Transfer with calibration frozen on \textsc{HSSD}.} On \textsc{ARKitScenes}, (a) shows class-agnostic box AP and (b) shows voxel-matched false positives and misses at 32 views. (c) reports instance F1 on eight \textsc{Replica} rooms.}
  \label{fig:real_lidar}
  \vspace{-2pt}
\end{figure*}

\begin{table*}[t]
  \centering
  \caption{\textbf{Class-agnostic \textsc{ARKitScenes 3DOD} Val-50~\cite{baruch2021arkitscenes} ($536$ OBBs, \textsc{HSSD}-locked thresholds).} Box metrics fit predicted point extents in each GT box's local frame and average across scans (not official detector AP); FP, Miss, and IdE use voxel matching. Shared \textsc{YOLOv8x-World}+\textsc{SAM-L}+\textsc{CLIP} proposals; \texttt{NO-VOID} yields identical reported metrics at all three budgets.}
  \label{tab:arkitscenes_val50}
  \renewcommand{\arraystretch}{0.88}
  \resizebox{\textwidth}{!}{%
  \begin{tabular}{l ccc ccc ccccc}
    \toprule
    \textbf{3D Memory / Mapper ($0$ \textsc{ARKitScenes} Tuning)} & \multicolumn{3}{c}{\textbf{Sparse $K{=}8$ ($378$ Vis.\ GT)}} & \multicolumn{3}{c}{\textbf{Medium $K{=}16$ ($471$ Vis.\ GT)}} & \multicolumn{5}{c}{\textbf{Dense $K{=}32$ ($522$ Vis.\ GT)}} \\
    \cmidrule(lr){2-4}\cmidrule(lr){5-7}\cmidrule(lr){8-12}
    \emph{(50 Validation Visits, Handheld iPad LiDAR)} & \textbf{BoxAP$_{25}$}$\uparrow$ & \textbf{BoxF1}$\uparrow$ & \textbf{FP / Miss}$\downarrow$ & \textbf{BoxAP$_{25}$}$\uparrow$ & \textbf{BoxF1}$\uparrow$ & \textbf{FP / Miss}$\downarrow$ & \textbf{BoxAP$_{25}$}$\uparrow$ & \textbf{BoxF1}$\uparrow$ & \textbf{VoxF1}$\uparrow$ & \textbf{FP ($\Delta\%$)}$\downarrow$ & \textbf{Miss / IdE}$\downarrow$ \\
    \midrule
    \textsc{Append-Only} (Unmerged Raw 3D) & $17.61$ & $12.17$ & $1089 / 356$ & $19.69$ & $10.41$ & $2190 / 429$ & $18.61$ & $7.90$ & $2.84$ & $4321$ & $459 / 4854$ \\
    \textsc{ConceptGraphs} (ICRA'24)~\cite{gu2024conceptgraphs} & $18.43$ & $13.00$ & $1017 / 353$ & $23.81$ & $12.49$ & $1846 / 415$ & $29.65$ & $11.74$ & $6.38$ & $3025$ & $427 / 3469$ \\
    \textsc{3D-Mem} (CVPR'25 Off.\ $\text{min}{=}2$ / $\text{min}{=}1$)~\cite{yang2025threedmem} & $4.97 / 18.29$ & $7.31 / 12.88$ & $\best{37} / 373$ & $15.17 / 23.21$ & $19.15 / 12.23$ & $\best{161} / 437$ & $25.95 / 28.45$ & $23.65 / 11.26$ & $16.01$ & $478 / 3102$ & $440 / 930$ \\
    \textsc{OnlineAnySeg} (CVPR'25 Off.\ $w{\ge}2$ / $w{\ge}1$)~\cite{tang2025onlineanyseg} & $8.35 / \best{19.32}$ & $10.81 / 13.36$ & $48 / 368$ & $21.82 / \best{26.50}$ & $24.80 / 13.68$ & $193 / 431$ & $30.94 / 33.58$ & $28.54 / 13.26$ & $\best{19.18}$ & $480 / 2734$ & $425 / 915$ \\
    \textsc{OV-Octree-Graph} (ICCV'25)~\cite{wang2025ovoctreegraph} & $18.39$ & $12.99$ & $1003 / 354$ & $21.97$ & $13.41$ & $1632 / 421$ & $26.12$ & $15.14$ & $7.83$ & $2042$ & $439 / 2494$ \\
    \textsc{OVI-MAP} (CVPR'26 $\text{min}{=}2$ / $\text{min}{=}1$)~\cite{ovimap2026} & $14.56 / 14.86$ & $\best{19.08} / 16.63$ & $168 / 365$ & $19.68 / 16.25$ & $\best{28.85} / 18.95$ & $408 / 419$ & $23.83 / 20.05$ & $\best{30.49} / 21.11$ & $16.91$ & $668 / 1417$ & $424 / 1103$ \\
    \textsc{PBD-AG} (2026 Binary Vis.\ Gate)~\cite{pbdag2026} & $\sbest{18.71}$ & $13.51$ & $950 / 353$ & $23.82$ & $14.11$ & $1554 / 417$ & $30.18$ & $15.09$ & $8.36$ & $2107$ & $430 / 2552$ \\
    \midrule
    \multicolumn{12}{l}{\emph{Shared \method Zero-Shot Base Sinkhorn Tracks --- Varying Only Revision Gate:}} \\
    Base Sinkhorn (\textsc{Append-Only}) & $17.80$ & $12.91$ & $1002 / \best{352}$ & $24.50$ & $12.37$ & $1821 / \best{418}$ & $34.23$ & $11.98$ & $6.32$ & $2930$ ($0\%$) & $\best{426} / 3369$ \\
    Base Sinkhorn $+$ $\text{min}{=}2$ (Count-Filter Abl.) & $7.77$ & $11.37$ & $45 / 370$ & $18.14$ & $22.53$ & $169 / 437$ & $31.82$ & $28.11$ & $17.22$ & $\best{436}$ ($-85\%$) & $438 / \best{883}$ \\
    Base $+$ \textsc{PBD-AG} Cont.\ ($\sum w_{\text{ext}}$) & $18.39$ & $15.30$ & $797 / 353$ & $24.55$ & $17.29$ & $1103 / 421$ & $33.71$ & $20.31$ & $11.10$ & $1403$ ($-52.1\%$) & $429 / 1843$ \\
    Abl.: \texttt{VisOnly} / Det.-Only \dveg & $18.29 / 18.46$ & $13.92 / 14.84$ & $898 / 811^\ddagger$ & $\sbest{24.89} / 24.88$ & $15.06 / 16.45$ & $1416 / 1181^\ddagger$ & $34.29 / \sbest{34.30}$ & $17.09 / 19.34$ & $10.26$ & $1877 / 1470$ & $428 / 1910$ \\
    \texttt{DEV-41} Full-Mono ($\lambda_{\text{MH}}{=}3.59$ / $\lambda_{B}{=}3.98$) & $18.44 / 18.44$ & $14.54 / 14.61$ & $853 / 847^\ddagger$ & $24.84 / 24.81$ & $16.20 / 16.48$ & $1271 / 1250^\ddagger$ & $34.19 / 34.20$ & $18.62 / 18.79$ & $10.17$ & $1636 / 1616$ & $428 / 2057$ \\
    \rowcolor{varrow}
    \textbf{\method (\textsc{SAM+Rel}, $\lambda_{K4}{=}9.44$)$^*$} & $18.47$ & $15.17$ & $813 / \best{352}$ & $24.79$ & $17.20$ & $1143 / 421$ & $34.11$ & $20.16$ & $10.78$ & $1463$ ($\mathbf{-50.1\%}$) & $429 / 1903$ \\
    \rowcolor{oursrow}
    \textbf{\method (\textsc{SAM+Rel}, $\lambda_{\text{MH}}{=}4.55$)$^*$} & $18.43$ & $14.61$ & $846 / \best{352}$ & $24.88$ & $16.46$ & $1252 / 421$ & $\best{34.52}$ & $18.68$ & $10.12$ & $1627$ ($\mathbf{-44.5\%}$) & $428 / 2068$ \\
    \bottomrule
  \end{tabular}%
  }
  \par\vspace{1.5pt}
  {\scriptsize $^*$Identical reported metrics with \texttt{NO-VOID}. $^\ddagger$Paired voxel-matched FPs in method order. On $\text{min}{=}2/1$ rows, FP/Miss columns show $\text{min}{=}2$ except $K{=}32$ FP (both shown); VoxF1 and $K{=}32$ Miss/IdE show $\text{min}{=}2$.\par}
  \vspace{-2pt}
\end{table*}

\paragraph{Real handheld scans.}
Across 50 \textsc{ARKitScenes} visits at 32 views, the four-view calibration reduces voxel-matched false positives from 2,930 with append-only memory to 1,463. Misses increase from 426 to 429 (\cref{tab:arkitscenes_val50,fig:real_lidar}). Box AP at IoU 0.25 is nearly unchanged: $34.11\%$ for \method and $34.23\%$ for append-only memory. Continuous \textsc{PBD-AG} yields fewer false positives (1,403) with the same 429 misses, with box AP of $33.71\%$. The multi-horizon calibration yields box AP of $34.52\%$ at 32 views, with 1,627 false positives and 428 misses.

The definition of a correct record matters. At 16 views, only 25 of 769 eligible records satisfy the box-overlap criterion. AUROC is 0.713 for \textsc{Soft3D}, 0.722 for fixed \textsc{SAM+Rel}, 0.740 for mask-box overlap alone, and 0.756 for the fitted score. Under a partial-surface matching criterion, AUROC falls to $0.51$--$0.53$. Box-level discrimination therefore does not establish comparable performance for partially observed surfaces.

\paragraph{Reconstructed rooms.}
On eight \textsc{Replica} rooms, \method with four-view calibration improves instance F1 at IoU 0.25 over both the visibility-only and detector-only updates at each view budget (\cref{fig:real_lidar}c). F1 is $41.1\%$, $49.0\%$, $59.0\%$, and $57.9\%$ at 4, 8, 16, and 32 views, respectively. At 32 views, false positives fall from 382 with append-only memory to 151, while AP remains within $63.4$--$63.5\%$. As in the handheld scans, the largest change is in the number of spurious records retained.

\subsection{Identity Across Views and Target Selection}
\label{sec:exp_active}

\paragraph{Object identity across views.}
We count a task as exactly solved only when its predicted records match all distinct target instances one to one. Four views expose every target in 49 of the 85 \textsc{ActiveBench-3D} tasks, and the detector proposes every target in only 44. At four views, \method has higher 3D F1 than continuous \textsc{PBD-AG} on shared associations ($65.0\%$ versus $64.3\%$), but exactly solves one fewer task (18 versus 19). At six views it solves 20 tasks and reaches $69.3\%$ F1 (\cref{tab:activebench_main}). Across four, six, and eight views it exceeds the standalone mapping baselines on both metrics. With detector proposals and no vision-language model, it solves 7 of 85 four-view tasks, compared with 6 for the same-feature tree ensemble and 1--2 for the external methods evaluated in this setting. These comparisons distinguish errors in identity from targets that never enter memory.

\begin{table*}[t]
  \centering
\caption{\textbf{Object identity in 85 tasks from 27 buildings.} Strict success requires an exact one-to-one correspondence between predicted and target objects. Track~A uses vision-language proposals at four, six, or eight views. Track~B uses detector proposals at four views. Memory parameters are fixed on \textsc{HSSD}.}
  \label{tab:activebench_main}
  \renewcommand{\arraystretch}{0.88}
  \resizebox{\textwidth}{!}{%
  \begin{tabular}{l ccc ccc ccc | ccc}
    \toprule
    \textbf{Method (Identical Shared Frames)} & \multicolumn{3}{c}{\textbf{Track~A $K{=}4$ (Ceil $49/85$)}} & \multicolumn{3}{c}{\textbf{Track~A $K{=}6$ (Ceil $72/85$)}} & \multicolumn{3}{c|}{\textbf{Track~A $K{=}8$ (Ceil $85/85$)}} & \multicolumn{3}{c}{\textbf{Track~B Zero-VLM ($K{=}4$)}} \\
    \cmidrule(lr){2-4}\cmidrule(lr){5-7}\cmidrule(lr){8-10}\cmidrule(lr){11-13}
    \emph{($0$ Retraining, $256^2$ FP16 SAM)} & \textbf{3D-F1}$\uparrow$ & \textbf{Strict (VC$\%$)}$\uparrow$ & \textbf{Unm / IdE}$\downarrow$ & \textbf{3D-F1}$\uparrow$ & \textbf{Strict}$\uparrow$ & \textbf{Unm / IdE}$\downarrow$ & \textbf{3D-F1}$\uparrow$ & \textbf{Strict}$\uparrow$ & \textbf{Unm / IdE}$\downarrow$ & \textbf{3D-F1}$\uparrow$ & \textbf{Strict}$\uparrow$ & \textbf{IdE / MAE}$\downarrow$ \\
    \midrule
    \textsc{3D-Mem} (CVPR'25 Off.\ $\text{min}{=}2$)~\cite{yang2025threedmem} & $21.0$ & $3$ ($6.1\%$) & $\best{7} / 266$ & $35.5$ & $4$ & $\best{11} / 228$ & $42.3$ & $5$ & $\best{12} / 208$ & --- & --- & --- \\
    \textsc{3D-Mem} (\texttt{DEV} $\text{min}{=}1$) / \textsc{OAS} ($w{\ge}1$) & $51.7/51.1$ & $6$ ($12.2\%$) & $56 / 213$ & $57.7/56.6$ & $6$ & $76 / 200$ & $60.7/59.0$ & $4$ & $96 / 208$ & --- & --- & --- \\
    \textsc{OV-Octree-Graph} (ICCV'25 Calib.)~\cite{wang2025ovoctreegraph} & $49.1$ & $7$ ($14.3\%$) & $51 / 222$ & $54.5$ & $6$ & $56 / 207$ & $56.3$ & $5$ & $60 / 209$ & --- & --- & --- \\
    \textsc{ConceptGraphs} (ICRA'24 Calib.)~\cite{gu2024conceptgraphs} & $51.3$ & $5$ ($10.2\%$) & $57 / 217$ & $57.2$ & $5$ & $73 / 209$ & $60.9$ & $5$ & $89 / 216$ & $32.8$ & $1/85$ & $300 / 2.08$ \\
    \textsc{ReView}~\cite{review2026} / \textsc{OVI-MAP} (CVPR'26)~\cite{ovimap2026} & $51.1/52.4$ & $5/6$ ($12.2\%$) & $58 / 210$ & $57.4/59.3$ & $6/7$ & $77 / 191$ & $60.4/63.8$ & $4/6$ & $89 / 192$ & $34.1/33.8$ & $2/1$ & $286 / 2.01$ \\
    \textsc{PBD-AG} (Standalone Calib.)~\cite{pbdag2026} & $51.9$ & $7$ ($14.3\%$) & $61 / 214$ & $58.1$ & $7$ & $77 / 198$ & $61.3$ & $8$ & $85 / 205$ & --- & --- & --- \\
    \textsc{SameFeature-ExtraTrees} (32-D) & $60.3$ & $11$ ($22.4\%$) & $63 / 195$ & $67.3$ & $15$ & $80 / 185$ & $67.9$ & $11$ & $103 / 202$ & $48.7$ & $6/85$ & $251 / 1.82$ \\
    \midrule
    \multicolumn{13}{l}{\emph{Same Frozen \method Base Sinkhorn Association --- Varying Only Revision Policy:}} \\
    \textsc{Append-Only} (Never Retract) & $62.7$ & $16$ ($32.7\%$) & $76 / 200$ & $66.4$ & $16$ & $102 / 200$ & $66.7$ & $14$ & $125 / 216$ & $49.8$ & $4/85$ & $240 / 1.69$ \\
    \method $+$ \textsc{PBD-AG} Disc.~\cite{pbdag2026} & $63.5$ & $17$ ($34.7\%$) & $67 / 193$ & $67.3$ & $17$ & $83 / 187$ & $68.1$ & $15$ & $100 / 196$ & --- & --- & --- \\
    \method $+$ \textsc{PBD-AG} Cont.\ ($k4$ / $\text{MH}$) & $\sbest{64.3}/63.9$ & $\best{19/19}$ ($38.8\%$) & $55 / 185$ & $68.4/68.3$ & $19/19$ & $67 / 176$ & $68.6/69.0$ & $18/18$ & $79 / 184$ & --- & --- & --- \\
    Det.-Only \dveg (\texttt{Full}) & $63.2$ & $17$ ($34.7\%$) & $56 / 187$ & $68.0$ & $18$ & $68 / 176$ & $69.0$ & $16$ & $84 / 184$ & $45.9$ & $6/85$ & $243 / 1.77$ \\
    \texttt{DEV-41} Full-Mono (\texttt{NoVoid} / $k4$) & $64.1/64.1$ & $\best{19}/18$ & $48 / \sbest{181}$ & $68.2/\sbest{69.0}$ & $19/\best{20}$ & $56 / \sbest{167}$ & $68.5/69.1$ & $18/\best{19}$ & $70 / \sbest{176}$ & $\best{50.1}^*$ & $5/85$ & $\sbest{237} / \best{1.66}$ \\
    \rowcolor{varrow}
    \textbf{\method (\textsc{SAM+Rel}, $\lambda_{\text{MH}}{=}4.55$)} & $63.7$ & $18^\dagger$ ($36.7\%$) & $55 / 185$ & $68.4$ & $18$ & $67 / 173$ & $\best{70.0}$ & $18$ & $80 / 178$ & $\best{50.1}$ & $5/85$ & $\sbest{237} / \best{1.66}$ \\
    \rowcolor{oursrow}
    \textbf{\method (\textsc{SAM+Rel}, $\lambda_{K4}{=}9.44$)} & $\best{65.0}$ & $18$ ($36.7\%$) & $42 / \best{174}$ & $\best{69.3}$ & $\best{20}$ & $53 / \best{163}$ & $\sbest{69.1}$ & $18$ & $69 / \best{175}$ & $49.4$ & $\best{7/85}$ & $\best{236} / 1.68$ \\
    \bottomrule
  \end{tabular}%
  }
  \par\vspace{1.5pt}
  {\scriptsize $^\dagger$\texttt{NO-VOID MH} solves $19/85$ tasks ($19/49$ within the 4-view visibility ceiling, $38.8\%$; MAE $1.224$) at $K{=}4$. $^*$Same value at \texttt{MH} and Track-B lock ($\lambda{=}3.98$). At $K{=}8$, the $1024^2$ \textsc{SAM} Log variant reaches $70.2\%$ F1 and $19/85$.\par}
  \vspace{-2pt}
\end{table*}

\begin{figure*}[t]
  \centering
  \includegraphics[width=0.89\textwidth]{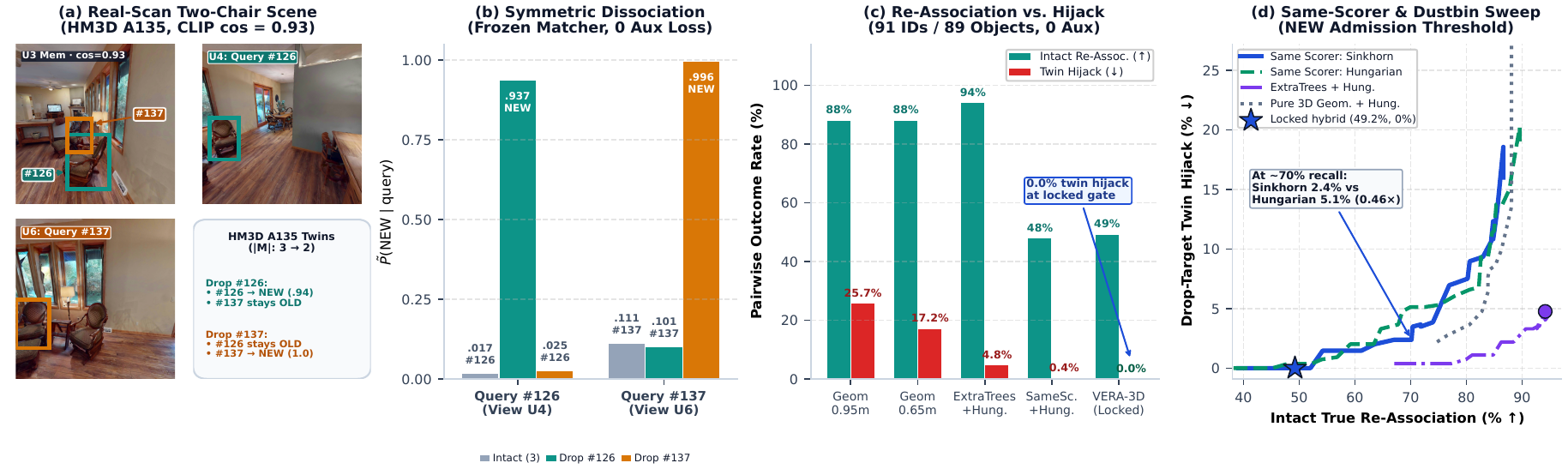}
  \vspace{-3pt}
  \caption{\textbf{Identity binding under record deletion.} (a--b) Removing either \texttt{A135} chair record sends its detection to \texttt{NEW}. (c) Re-association and look-alike errors. (d) At about $70\%$ recall, these errors reach $2.38\%$ for Sinkhorn and $5.13\%$ for Hungarian on identical scores.}
  \label{fig:exp2_matcher}
  \vspace{-2pt}
\end{figure*}

\paragraph{Does the association preserve identity?}
We remove the target record or a similar distractor, keeping the number of remaining candidates fixed (\cref{fig:exp2_matcher}). After target removal, geometry-only matching assigns the detection to a neighboring record for $80.2\%$ of 126 objects. Sinkhorn association reduces that rate to $13.5\%$, with $77.0\%$ recall when the target is still present. Removing the unmatched option increases duplicate splits from 5 to 14 in the 89-object test. When both assignment algorithms receive identical affinity scores at roughly $70\%$ intact recall, erroneous reassignment is $5.13\%$ for Hungarian matching and $2.38\%$ for Sinkhorn. Their accumulated identity errors over full sequences are close (188 and 187, respectively).

\begin{table*}[t]
  \centering
\caption{\textbf{Target verification in 27 buildings.} The left panel compares look-back and visibility-guided observations on 115 events with a distractor. The right panel measures recovery of 125 real targets and termination of searches for 39 false targets, with up to three observations.}
  \label{tab:exp3_rua}
  \renewcommand{\arraystretch}{0.88}
  \resizebox{\textwidth}{!}{%
  \begin{tabular}{llcccc | lccccc}
    \toprule
    \textbf{Part A: Distractor Verification ($N{=}115$)} & \textbf{Camera} & \textbf{Corr}$\uparrow$ & \textbf{Wrong}$\downarrow$ & \textbf{AUC$_{10}$}$\uparrow$ & \textbf{@$\le\!6.1\%$W}$\uparrow$ & \textbf{Part B: Multi-Step $B{\le}3$ ($164$ Anch.)} & \textbf{True ($B{=}3$)}$\uparrow$ & \textbf{Ghost$\%$}$\downarrow$ & \textbf{Abort}$\uparrow$ & \textbf{WstM}$\downarrow$ & \textbf{Net ($B{=}1/2/3$)}$\uparrow$ \\
    \midrule
    2D \textsc{RGB/CLIP}~\cite{affordharness2026,dejavenu2026} & Look-Back & $29.6\%$ & $13.9\%$ & $1.3\%$ & $16.5\%$ & 2D \textsc{RGB/CLIP} Working Mem. & $70$ ($56.0\%$) & $59.0\%$ & $0/39$ & --- & $+23/+24/+24$ \\
    \textsc{3D-Mem}(2/1) / \textsc{OAS}(1) & Look-Back & $46.1/47.8\%$ & $8.7/10.4\%$ & $23.7/26.6\%$ & $41.7/48.7\%$ & Strong 3D (\textsc{ConceptGraphs}) & $100$ ($80.0\%$) & $74.4\%$ & $0/39$ & --- & $+65/+64/+65$ \\
    \textsc{OV-Octree} / Strong 3D / \textsc{PBD-AG} & Look-Back & $45.2/\best{50.4}\%$ & $8.7/9.6\%$ & $23.9/37.3\%$ & $45.2/49.6\%$ & Base Sinkhorn (\textsc{Append-Only}) & $\best{101}$ ($80.8\%$) & $79.5\%$ & $0/39$ & $177.3\,\text{m}$ & $+65/+63/+65$ \\
    \rowcolor{varrow}
    \textbf{\method (Base / Det.-Full)} & Look-Back & $47.8/45.2\%$ & $\best{2.6\%}$ & $\best{47.1}/45.9\%$ & $\best{55.6}/54.8\%$ & \textsc{PBD-AG} (\S 3.3 3D Vis.)~\cite{pbdag2026} & $97$ ($77.6\%$) & $66.7\%$ & $4/39$ & $186.1\,\text{m}$ & $+66/+65/+66$ \\
    \midrule
    \textsc{3D-Mem} / \textsc{OAS} / \textsc{OV-Octree} & 3D Vis.-G. & $52.2\text{--}59.1\%$ & $8.7\text{--}12.2\%$ & $16.3\text{--}22.4\%$ & $20.9\text{--}30.4\%$ & Det.-Only \dveg (\texttt{Full}) & $95$ ($76.0\%$) & $51.3\%$ & $8/39$ & $189.7\,\text{m}$ & $+71/+69/+70$ \\
    Strong 3D / \textsc{PBD-AG}~\cite{pbdag2026} & 3D Vis.-G. & $\best{66.1\%}$ & $12.2\%$ & $37.5\%$ & $53.9\%$ & \method (\textsc{SAM+Rel}, $\lambda_{K4}{=}9.44$) & $86$ ($68.8\%$) & $\best{46.2\%}$ & $\best{14/39}$ & \textbf{147.4\,m} & $+65/+63/+64^*$ \\
    \rowcolor{varrow}
    \textbf{\method (Base / Det.-Full)} & 3D Vis.-G. & $61.7/57.4\%$ & $\best{6.1\%}$ & $45.8/\best{47.2\%}$ & $\best{67.8}/66.1\%$ & \method (\textsc{SAM} Log, $\lambda_{K4}{=}7.29$) & $91$ ($72.8\%$) & $51.3\%$ & $12/39$ & $152.6\,\text{m}$ & $+68/+66/+67$ \\
    \midrule
    \textsc{Qwen3-VL-4B} (Vision-Only) & LB / Vis.-G. & $15.7/23.5\%$ & $37.4/45.2\%$ & --- & Net $-25$ & \cellcolor{varrow}\textbf{\method (\textsc{SAM+Rel}, $\lambda_{\text{MH}}{=}4.55$)} & \cellcolor{varrow}$96$ ($76.8\%$) & \cellcolor{varrow}$53.8\%$ & \cellcolor{varrow}$11/39$ & \cellcolor{varrow}$172.0\,\text{m}$ & \cellcolor{varrow}$\sbest{+71/+69/+70}$ \\
    \textsc{Qwen3-VL-4B} $+$ Strong 3D / \textbf{\method} & LB / Vis.-G. & $42.6/39.1^\dagger$ & $7.0/\best{3.5\%}$ & --- & Net $+41$ & \cellcolor{oursrow}\textbf{\texttt{DEV-41} Full-Mono ($\lambda_{\text{MH}}{=}3.59$)} & \cellcolor{oursrow}$96$ ($76.8\%$) & \cellcolor{oursrow}$51.3\%$ & \cellcolor{oursrow}$12/39$ & \cellcolor{oursrow}$175.7\,\text{m}$ & \cellcolor{oursrow}$\best{+72/+70/+71}$ \\
    \bottomrule
  \end{tabular}%
  }
  \par\vspace{1.5pt}
  {\scriptsize $^*$Under $k4$ ($\lambda{=}9.44$), false-anchor travel is $147.4\,\text{m}$ and $86/125$ true anchors are recovered; under \texttt{MH} ($\lambda{=}4.55$), travel is $172.0\,\text{m}$ and $96/125$ are recovered (det.-only \texttt{Full}: $189.7\,\text{m}$, $95/125$; \textsc{Append-Only}: $177.3\,\text{m}$, $101/125$). $^\dagger$Under Vis.-G.: Strong 3D $53.0\%$ ($8.7\%$ wrong, count net $+51$) \vs \method $47.0\%$ ($\mathbf{7.0\%}$ wrong, count net $+46$).\par}
  \vspace{-2pt}
\end{table*}

\paragraph{Consequences for target selection.}
Across 115 events with a distractor, the base and detector-only \method variants select the wrong instance in $2.6\%$ of look-back trials, compared with $8.7$--$10.4\%$ for the comparison rules (\cref{tab:exp3_rua}). In a separate search task with up to three observations, append-only memory never stops searching for any of the 39 false targets and recovers 101 of the 125 real targets. The four-view calibration stops 14 false searches and recovers 86 real targets. The multi-horizon calibration stops 11 false searches and recovers 96 real targets. Stronger pruning reduces travel on false targets (147.4 versus 172.0 metres under the two calibrations), but can also stop the search for a real one.

\begin{table*}[t]
  \centering
\caption{\textbf{Public video and multi-turn question answering.} The six-frame \textsc{VSI-Bench} evaluation uses visual odometry~\cite{yang2025vsibench}. \textsc{OST-Bench} measures counting and existence on conversational turns~\cite{lin2025ostbench}. S1 denotes five-fold answer fusion with fixed 3D memory.}
  \label{tab:vsibench_compact}
  \renewcommand{\arraystretch}{0.88}
  \resizebox{\textwidth}{!}{%
  \begin{tabular}{l cccc ccc | l cccc}
    \toprule
    \textbf{\textsc{VSI-Bench} Method ($K{=}6$ VO)} & \multicolumn{4}{c}{\textbf{\textsc{VSI-Bench-Debiased} ($251$)}} & \multicolumn{3}{c|}{\textbf{Full ($565$)}} & \textbf{NeurIPS'25 \textsc{OST-Bench} ($0$ Train)} & \multicolumn{3}{c}{\textbf{Counting ($315$ / $\ge\!4$)}} & \textbf{Exist.\ ($97$)} \\
    \cmidrule(lr){2-5}\cmidrule(lr){6-8}\cmidrule(lr){10-12}\cmidrule(lr){13-13}
    \emph{(202 Rooms, Pose-Free Video)} & \textbf{Ex$\%$} & \textbf{MRA}$\uparrow$ & \textbf{@}${\pm 1}\uparrow$ & \textbf{MAE}$\downarrow$ & \textbf{Ex$\%$} & \textbf{MRA}$\uparrow$ & \textbf{MAE}$\downarrow$ & \emph{(286 Real Multi-Turn Scans)} & \textbf{Acc$\%$}$\uparrow$ & \textbf{MRA}$\uparrow$ & \textbf{T$\ge\!4\%$}$\uparrow$ & \textbf{Acc (Rec$\%$)}$\uparrow$ \\
    \midrule
    \emph{Blind Constant ``$2$'' ($0$ imgs)} & \emph{$19.9$} & \emph{$29.9$} & \emph{$40.2$} & \emph{$4.036$} & \emph{$53.5$} & \emph{$61.8$} & \emph{$1.917$} & \textsc{ConceptGraphs} / \textsc{OVI-MAP} (0-VLM) & $50.5/53.0$ & $54.3/55.8$ & $51.9/55.8$ & $65.0$ ($35.9$) \\
    \textsc{3D-Mem} (Off.\ $\text{min}{=}2$ / $\text{min}{=}1$)~\cite{yang2025threedmem} & $1.2/15.1$ & $2.3/31.7$ & $5.2/37.5$ & $5.85/3.29$ & $1.4/16.5$ & $2.3/26.3$ & $3.77/2.82$ & \textsc{3D-Mem} ($\text{min}{=}2$, 0-VLM)~\cite{yang2025threedmem} & $47.9$ & $48.2$ & $50.0$ & $48.5$ ($5.7$) \\
    \textsc{OAS} / \textsc{OV-Octree} / \textsc{PBD-AG} & $13.6\text{--}15.1$ & $30.6\text{--}31.5$ & $36.3\text{--}38.3$ & $3.32\text{--}3.35$ & $15.8\text{--}16.6$ & $25.7\text{--}26.4$ & $2.86\text{--}2.89$ & \textsc{Qwen3-VL-4B} Direct (Multi-Turn) & $67.6$ & $74.2$ & $71.2$ & $\best{90.7}$ ($\best{86.8}$) \\
    \textsc{ConceptGraphs} / \textsc{OVI-MAP} & $15.1/15.5$ & $32.0/33.0$ & $37.9/41.4$ & $3.28/3.02$ & $16.6/19.1$ & $26.5/29.8$ & $2.83/2.38$ & \textsc{Qwen3-VL-4B} $+$ \textsc{3D-Mem}(1) & $66.7$ & $73.4$ & $67.3$ & $\best{90.7}$ ($\best{86.8}$) \\
    \rowcolor{varrow}
    \method (Zero-Shot / 5-Fold VO) & $13.2/13.6$ & $29.6/27.8$ & $36.3/35.9$ & $3.04/3.17$ & $18.1/18.9$ & $28.3/28.4$ & $2.17/2.14$ & \textsc{Qwen3-VL-4B} $+$ \textsc{3D-Mem}(2) & $\best{67.9}$ & $74.1$ & $\best{75.0}$ & $76.3$ ($60.4^\ddagger$) \\
    \textsc{Qwen3-VL-4B} Direct ($6$ imgs) & $16.7$ & $30.3$ & $40.6$ & $2.980$ & $33.8$ & $44.2$ & $1.701$ & \textsc{Qwen3-VL-4B} $+$ \textsc{OAS} / \textsc{PBD-AG} & $65.7/66.7$ & $72.7/73.0$ & $67.3/69.2$ & $90.7/87.6$ \\
    \textsc{Qwen3-VL-4B} $+$ \textsc{OVI-MAP} (S1)$^\S$ & $16.7$ & $31.5$ & $41.0$ & $\sbest{2.880}$ & $31.5$ & $42.6$ & $\sbest{1.690}$ & \textsc{Qwen3-VL-4B} $+$ \textsc{OV-Octree} & $67.6$ & $74.1$ & $69.2$ & $\best{90.7}$ ($\best{86.8}$) \\
    \rowcolor{oursrow}
    \textbf{\textsc{Qwen3-VL-4B} $+$ \method VO}$^\S$ & $\best{19.1}$ & $\best{34.8}$ & $\best{45.0}$ & $\best{2.849}$ & $\best{35.2}$ & $\best{46.3}$ & $\best{1.671}$ & \cellcolor{oursrow}\textbf{\textsc{Qwen3-VL-4B} $+$ \method (Ours)} & \cellcolor{oursrow}$\best{67.9}$ & \cellcolor{oursrow}$\best{74.2}$ & \cellcolor{oursrow}$\sbest{73.1}$ & \cellcolor{oursrow}$\best{90.7}$ ($\best{86.8}$) \\
    \bottomrule
  \end{tabular}%
  }
  \par\vspace{1pt}
  {\scriptsize $^\S$Symmetric 5-fold S1 answer fusion; under the same protocol, non-3D \texttt{SingleView-Max} achieves $19.9\%$ exact / $36.4\%$ MRA (Deb.) and $36.3\%$ exact / $47.9\%$ MRA (Full). $^\ddagger$\textsc{3D-Mem}(2) reduces positive-class recall by $26.4\,\text{pp}$ and existence accuracy by $14.4\,\text{pp}$.\par}
  \vspace{-2pt}
\end{table*}

\subsection{Video Counting and Multi-Turn Questions}
\label{sec:exp_transfer}

The value of object memory depends on what an answer requires (\cref{tab:vsibench_compact}). On the 251 debiased \textsc{VSI-Bench} questions, six-view \textsc{Qwen3-VL-4B} achieves $16.7\%$ exact counting accuracy. Five-fold fusion with \method raises this to $19.1\%$, below the $19.9\%$ of the single-view maximum baseline. Always answering two also gives $19.9\%$ on this subset and $53.5\%$ on the full 565 questions. Exact accuracy alone therefore provides limited evidence for cross-view counting.

On the 97 \textsc{OST-Bench} existence turns, direct \textsc{Qwen3-VL-4B} has $86.8\%$ recall for present objects. A two-observation filter reduces recall to $60.4\%$, whereas \method preserves $86.8\%$. Counting accuracy changes little with \method, from $67.6\%$ to $67.9\%$ on 315 turns. Here the clearer benefit is preserving evidence for a present object.

\subsection{Object Memory in Pre-Action Verification and Delivery}
\label{sec:exp_huscale}

\begin{figure*}[t]
  \centering
  \includegraphics[width=0.8\textwidth]{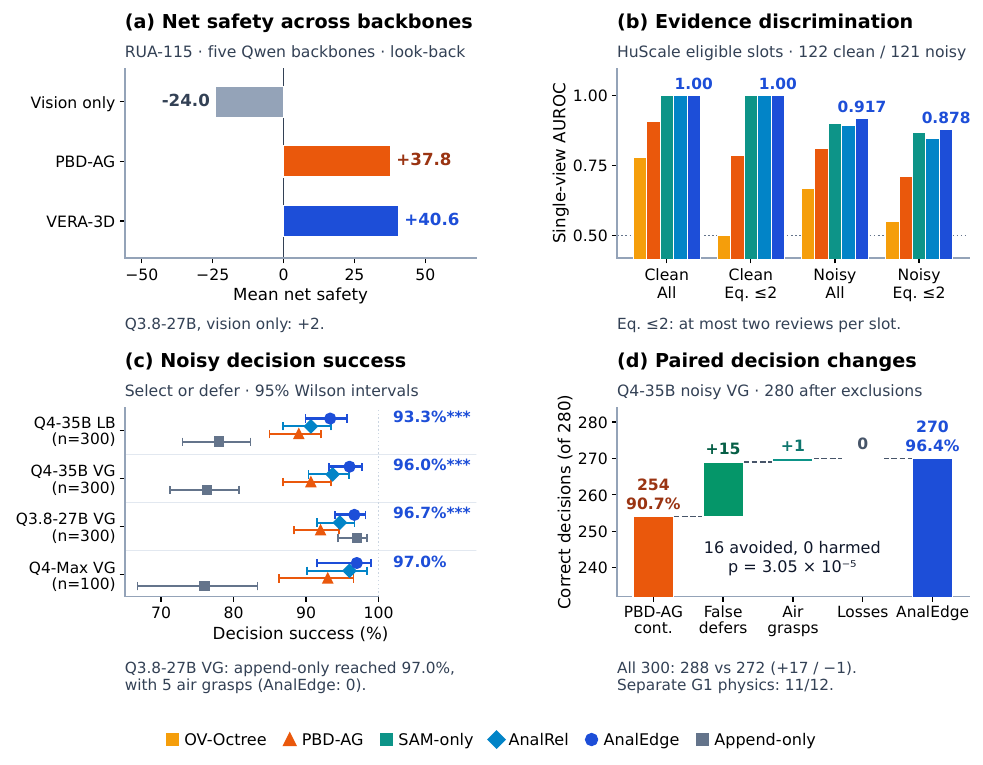}
  \vspace{-3pt}
  \caption{\textbf{Pre-action verification.} (a) Net safety across five \textsc{Qwen} backbones on RUA-115. (b--d) Simulated \textsc{HuScale} evidence discrimination, decision success (95\% Wilson intervals), and paired outcomes after excluding 20 previously inspected episodes. $^{***}p<0.001$ versus continuous \textsc{PBD-AG} (paired McNemar test).}
  \label{fig:huscale_crossgen}
  \vspace{-2pt}
\end{figure*}

\begin{table*}[t]
  \centering
\caption{\textbf{Pre-action verification across models and sensing conditions.} Left: five \textsc{Qwen} backbones use fixed memory outputs. Right: success on \textsc{HuScale} with a common initial target proposal assisted by ground-truth projection, initial probability $p_0=0.75$, and one threshold calibrated per rule on 20 development episodes. LB denotes a look-back view and VG a visibility-guided view.}
  \label{tab:huscale_crossgen}
  \renewcommand{\arraystretch}{0.88}
  \resizebox{\textwidth}{!}{%
  \begin{tabular}{l cccc | l cccccc}
    \toprule
    \textbf{\textsc{Qwen} Backbone} & \textbf{RUA LB Net} & \textbf{RUA VG Net} & \textbf{OST-315 Acc} & \textbf{VSI-Deb} & \textbf{\textsc{HuScale-RUA-300}} & \textbf{Vision} & \textbf{Append} & \textbf{3D-Mem} & \textbf{OV-} & \textbf{PBD-} & \textbf{\method} \\
    \emph{(Greedy, No-Think)} & \emph{Vis-Only / PBD / Ours} & \emph{PBD / Ours} & \emph{Dir / Ours ($\Delta$Y)} & \emph{Dir / Ours} & \emph{(Noise, Model, Pol., $n$)} & \textbf{Only} & \textbf{Only} & ($\text{min}{=}2$) & \textbf{Octree} & \textbf{AG} & \textbf{(\textsc{AnalEdge})} \\
    \midrule
    \textsc{Qwen3-VL-4B}~\cite{bai2025qwen3vl} & $-25 / +41 / \best{+41}$ & $\best{+51} / +46$ & $67.6 / \best{67.9}$ ($0.0$) & $16.7 / \best{19.1}$ & \emph{Noisy} \textsc{Q4-35B}, \texttt{LB} ($300$) & $51.7$ & $78.0$ & $83.7$ & $82.3$ & $89.0$ & $\best{93.3}^{***}$ \\
    \textsc{Qwen3.5-9B-BF16} & $-26 / +38 / \best{+39}$ & $\best{+50} / +44$ & $61.3 / \best{62.5}$ ($-1.9$) & $9.6 / \best{14.7}$ & \emph{Noisy} \textsc{Q4-35B}, \texttt{VG} ($300$) & $51.7$ & $76.3$ & $83.3$ & $84.7$ & $90.7$ & $\best{96.0}^{***}$ \\
    \textsc{Qwen3.8-27B} & $+2 / +34 / \best{+40}$ & $\best{+44} / \best{+44}$ & $59.4 / \best{61.6}$ ($-1.9$) & $12.0 / \best{16.7}$ & \emph{Noisy} \textsc{Q3.8-27B}, \texttt{LB} ($300$) & $72.3$ & $83.0$ & $80.0$ & $80.0$ & $86.3$ & $\best{90.0}^{*}$ \\
    \textsc{Qwen4-35B-A3B} & $-51 / +38 / \best{+42}$ & $\best{+48} / +47$ & $\best{64.1} / 63.5$ ($-1.9$) & $10.8 / \best{17.5}$ & \emph{Noisy} \textsc{Q3.8-27B}, \texttt{VG} ($300$) & $58.7$ & $\best{97.0}^\ddagger$ & $80.7$ & $84.7$ & $92.0$ & $96.7^{***}$ \\
    \textsc{Qwen4-Max} & $-20 / +38 / \best{+41}$ & $\best{+49} / +45$ & $67.6 / \best{69.5}$ ($-1.9$) & $11.6 / \best{17.9}$ & \emph{Noisy} \textsc{Q4-Max}, \texttt{LB/VG} ($100$) & $52/60$ & $79/76$ & $82/82$ & $80/85$ & $88/93$ & $\best{90}/\best{97}$ \\
    \midrule
    \cellcolor{oursrow}\textbf{5-Backbone Mean} & \cellcolor{oursrow}$-24.0 / 37.8 / \best{+40.6}$ & \cellcolor{oursrow}$\best{+48.4} / 45.2$ & \cellcolor{oursrow}$64.0 / \best{65.0}$ ($-1.5$) & \cellcolor{oursrow}$12.1 / \best{17.2}$ & \emph{Clean} \textsc{Q4-35B}, \texttt{LB/VG} ($300$) & $51/53$ & $78/78$ & $84/85$ & $96/98$ & $96/98$ & $\best{98}^*/\best{98}$ \\
    \multicolumn{5}{l|}{\scriptsize \emph{Mean across 5 backbones (same 115 events):} \texttt{LB} wrong \method $\mathbf{4.6}$ \vs \textsc{PBD-AG} $8.4$ ($0/6$ unrec.);} & \emph{Clean} \textsc{Q3.8-27B}, \texttt{LB/VG} ($300$) & $71/59$ & $83/98$ & $80/81$ & $95/98$ & $95/98$ & $\best{95}/\best{98}$ \\
    \multicolumn{5}{l|}{\scriptsize \texttt{VG} wrong $\mathbf{8.6}$ \vs $10.0$ (shorter nav.\ $5/5$ \vs \textsc{PBD-AG}). \emph{OST $\Delta$Y (pp):} \textsc{3D-Mem}(2) $-26.4$ to $-28.3$;} & \emph{Clean} \textsc{Q4-Max}, \texttt{LB/VG} ($300$) & $50/59$ & $78/76$ & $81/81$ & $96/98$ & $96/98$ & $\best{97}/\best{98}$ \\
    \multicolumn{5}{l|}{\scriptsize \textsc{PBD-AG} $-5.7$; \method $\mathbf{0.0\text{ to }{-}1.9}$. \emph{Empty/unparseable responses: $0/6{,}850$ new calls.}} & \cellcolor{varrow}\emph{Clean} \textsc{Q4-35B} Think ($100$) & \cellcolor{varrow}$78/68$ & \cellcolor{varrow}$77/77$ & \cellcolor{varrow}$82/82$ & \cellcolor{varrow}$96/99$ & \cellcolor{varrow}$96/99$ & \cellcolor{varrow}$\best{100}/\best{100}$ \\
    \bottomrule
  \end{tabular}%
  }
  \par\vspace{1.2pt}
  {\scriptsize Nominal two-sided exact McNemar \vs \textsc{PBD-AG} (unadjusted, same $n$ episodes for \texttt{LB}/\texttt{VG}): $^*p{<}0.05$, $^{***}p{<}10^{-3}$ (Clean \textsc{Q4-35B} \texttt{LB}: $p{=}0.0156$; \texttt{VG}: $p{=}1.0$). $^\ddagger$On noisy \textsc{Q3.8-27B} \texttt{VG}, \textsc{Append-Only} has higher decision success ($97.0\%$ \vs $96.7\%$), while \method yields higher net safety ($+290$ \vs $+286$), $0$ \vs $5$ air-grasp decisions, and $40.0\%$ \vs $60.0\%$ re-obs.\ (tied $271/280$ after excluding 20 previously inspected episodes). Think: \texttt{enable\_thinking=True} ($25$ ep./family, $100$ total).\par}
  \vspace{-2pt}
\end{table*}

\paragraph{Dependence on the model and the viewpoint.}
We give five \textsc{Qwen} backbones the same memory and measure net safety, the number of correct selections minus wrong selections among 115 distractor events. With a look-back view, the mean is $-24.0$ for vision alone, $+37.8$ for \textsc{PBD-AG}, and $+40.6$ for \method. The mean number of wrong selections falls from 8.4 with \textsc{PBD-AG} to 4.6 with \method (\cref{tab:huscale_crossgen} and \cref{fig:huscale_crossgen}a). With a visibility-guided view, \method still makes fewer wrong selections (8.6 versus 10.0), but \textsc{PBD-AG} has higher net safety ($+48.4$ versus $+45.2$). The advantage thus depends on whether avoiding a wrong selection outweighs deferring on a real target. On \textsc{OST-Bench}, memory improves exact counting on four of the five backbones. The mean gain across all five is one percentage point. On debiased \textsc{VSI-Bench}, fusion with unpruned Sinkhorn records exceeds fusion with revised records on four backbones.

\paragraph{Which decisions does revision change?}
We compare memory rules in \textsc{HuScale} under the same initial target proposals, camera poses, and noise. A correct decision selects the requested object when present or defers when it is absent. Among 121 eligible records under noisy depth and visual odometry, AUROC is 0.812 for continuous \textsc{PBD-AG}, 0.894 for the fixed support score (\textsc{AnalRel}), and 0.917 for the edge-sensitive variant (\textsc{AnalEdge}). Limiting every rule to at most two reviews gives 0.713, 0.847, and 0.878, respectively (\cref{fig:huscale_crossgen}b).

With a guided view and \textsc{Qwen4-35B-A3B}, \textsc{AnalEdge} makes 288 correct decisions in 300 episodes, compared with 272 for continuous \textsc{PBD-AG}. Twenty episodes had already been inspected during development. After excluding them in a post hoc sensitivity analysis, the counts are 270 and 254 out of 280. Of the 16 decisions that change, 15 avoid an unnecessary deferral and one avoids a grasp at an absent object. None changes from correct to incorrect (nominal two-sided exact McNemar $p=3.05\times10^{-5}$, \cref{fig:huscale_crossgen}d). The highest raw accuracy need not imply the fewest unsafe actions: with \textsc{Qwen3.8-27B} and a guided view, append-only memory scores $97.0\%$ versus $96.7\%$ for \textsc{AnalEdge}, but makes five grasp attempts at absent targets versus zero. Separate simulations verified execution of the underlying G1 motion routines in 11 of 12 trials.

\paragraph{Does better evidence improve delivery?}
The simulated G1 must deliver one of two similar bottles to a designated bin, then deliver the second bottle to a different bin or defer if it is absent. The agent localizes the bottles without ground-truth assistance. We apply the thresholds learned on the earlier 20 development episodes to 32 diagnostic and 64 held-out delivery episodes. Before an optional extra view, \textsc{AnalEdge} correctly decides 58 of the 64 held-out episodes versus 52 for continuous \textsc{PBD-AG} (seven corrections, one new error, nominal paired $p=0.0703$). Pooling both splits gives 89 versus 80 of 96 ($p=0.0117$). With a guided observation available, \textsc{AnalEdge} answers 60 of 64 held-out episodes correctly, one fewer than vision alone. It requests that observation in $36.5\%$ of all 96 episodes, compared with $100\%$ for vision alone (\cref{tab:delivery_main}).

\begin{table}[t]
\centering
\caption{\textbf{Dual-bottle delivery with an optional guided view.} Decision accuracy uses 64 held-out episodes. Extra-view rates use all 96 episodes. Completion requires the correct physical outcome on 16 held-out episodes.}
\label{tab:delivery_main}
\footnotesize
\begin{tabular*}{\columnwidth}{@{\extracolsep{\fill}}lrrr@{}}
\toprule
Policy & Correct & Extra view & Completed\\
\midrule
Vision only & $61/64$ & $100.0\%$ & $12/16$\\
Append-only & $48/64$ & $62.5\%$ & $9/16$\\
\textsc{3D-Mem} (two views) & $41/64$ & $2.1\%$ & $7/16$\\
Continuous \textsc{PBD-AG} & $54/64$ & $25.0\%$ & $10/16$\\
\method \textsc{AnalRel} & $58/64$ & $35.4\%$ & $12/16$\\
\method \textsc{AnalEdge} & $60/64$ & $36.5\%$ & $12/16$\\
\bottomrule
\end{tabular*}
\end{table}

In 16 held-out episodes with whole-body physics, policies issuing the same command in the same episode share its execution outcome. Both \method variants and vision alone complete 12 deliveries, compared with 10 for \textsc{PBD-AG}. Four failures occur during grasping or placement despite correct decisions. The paired completion difference between \textsc{AnalEdge} and \textsc{PBD-AG} is two episodes ($p=0.50$). This small sample illustrates how a corrected decision can change a delivery outcome, but does not establish a reliable increase in physical completion.

\section{Conclusion}
\label{sec:conclusion}

A visible surface can remain evidence for an object even after the detector stops reporting it. Across indoor scans, checking mask agreement and local depth before revising a record reduces the number of spurious objects retained, with little change in the number of missed objects on \textsc{ARKitScenes}. The benefit is clearest when an agent must choose whether to act: most corrected decisions in the noisy bottle-selection task preserve real targets on which continuous \textsc{PBD-AG} would have deferred.

\paragraph{Limits of the evidence.}
Segmentation and depth verify a physical surface, not its category. In scene \texttt{A068}, for example, a protruding wall shelf supports a record incorrectly labeled as a cabinet. Verification also cannot recover a target that was never proposed. Stronger pruning sacrifices recall, and the best counting or mapping result depends on the metric and view budget. In the bottle experiments, the edge-sensitive rule uses a threshold calibrated for the simulated sensor. With only the indoor calibration it makes 74 correct decisions in 96 noisy dual-delivery episodes, compared with 75 for continuous \textsc{PBD-AG}. The 300-episode task also uses assisted initial localization and predefined review views. The separate delivery evaluation removes that assistance, but its 16 physical trials are simulated. Performance with unconstrained robot viewpoints and on physical hardware remains open.

\FloatBarrier

{
  \small
  \raggedbottom
  \linespread{0.94}\selectfont
  \setlength{\parskip}{0pt}%
  \makeatletter
  \def\@openbib@code{%
    \setlength{\itemsep}{1.0pt}%
    \setlength{\parsep}{0pt}%
    \setlength{\parskip}{0pt}%
    \setlength{\topsep}{2pt}%
    \setlength{\partopsep}{0pt}%
  }%
  \makeatother
  \bibliographystyle{plain}
  \bibliography{references}
}

\end{document}